\documentclass[letterpaper, 10 pt, conference]{ieeeconf}
\IEEEoverridecommandlockouts
\usepackage[utf8]{inputenc}
\usepackage[T1]{fontenc}
\usepackage{times}
\usepackage{amsmath,amssymb}
\usepackage{graphicx}
\usepackage{booktabs}
\usepackage{multirow}
\usepackage{array}
\usepackage[font=footnotesize,labelsep=period,labelfont=normalfont]{caption}
\usepackage{url}
\usepackage[hidelinks]{hyperref}
\usepackage{xspace}
\hypersetup{pdftitle={Which VLAs Learn a Grasp That Transfers to New Object Positions?}}

\newcommand{\sk}{\textsc{Sketch}\xspace}
\newcommand{\pifive}{$\pi_{0.5}$\xspace}
\newcommand{\pizero}{$\pi_0$\xspace}
\newcommand{\code}[1]{\texttt{#1}}

\makeatletter
\newcommand{\floattopgap}{\vspace*{5pt}}
\def\@floatboxreset{\reset@font\normalsize\@setminipage\floattopgap}
\def\table{\def\@floatboxreset{\reset@font\footnotesize\@setminipage\floattopgap}\@float{table}}
\@namedef{table*}{\def\@floatboxreset{\reset@font\footnotesize\@setminipage\floattopgap}\@dblfloat{table}}
\makeatother

\begin{document}

\title{\LARGE \bf Which VLAs Learn a Grasp That Transfers to New Object Positions?}

\author{Zhengcheng Shen, Florian Fleckner, Jiaming Wang, Van Minh Do,\\
Volodymyr Shcherbyna, Huajian Zeng, Jens Lambrecht, and Linh Kastner}

\IEEEaftertitletext{\vspace{-0.6\baselineskip}
\begin{minipage}{\textwidth}\centering
\includegraphics[width=0.9\textwidth]{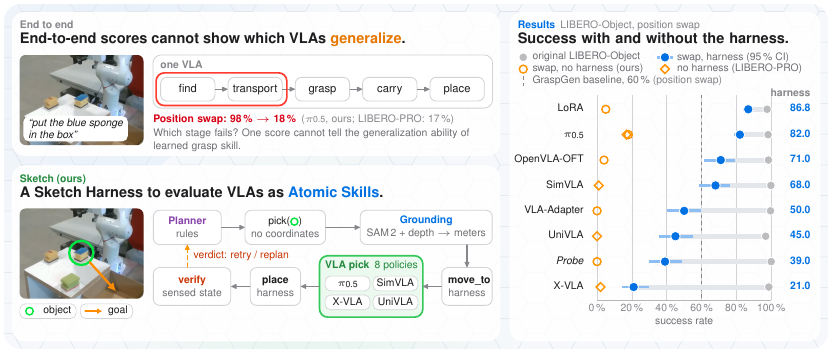}
\captionof{figure}{\textbf{End-to-end scores cannot show which VLAs learn a grasp that transfers.} \textit{Top left:} one VLA runs every stage, and success is scored only at the end. \textit{Bottom left:} in \sk, the circled object is located with SAM~2 and depth, a motion planner moves the gripper, and only the grasp is left to the learned policy. \textit{Right:} success on LIBERO-PRO's position swap of LIBERO-Object, on the original suite (grey), without the harness (orange; circles: our runs, diamonds: published) and with it (blue, 95\% interval). The dashed line marks GraspGen, a grasp generator not trained on LIBERO.}
\label{fig:teaser}
\end{minipage}\vspace{0.8\baselineskip}}

\maketitle
\thispagestyle{plain}
\pagestyle{plain}
\bstctlcite{IEEEexample:BSTcontrol}

\begin{abstract}
Vision-language-action (VLA) models are commonly evaluated end to end, where one policy must locate the target, reach it, grasp it, and complete the task. When such a policy fails under a distribution shift, the final score does not reveal which part of this chain failed. For instance, on the position swap of LIBERO-PRO, eight policies that achieve 96.8 to 100\% on LIBERO-Object fall to 0 to 18\%, and this collapse does not show whether their grasping ability itself fails to generalize. To isolate this ability, we introduce \sk, a modular evaluation harness that grounds the target, moves the gripper next to it, and leaves only the grasping stage to the evaluated policy. When only the pick is delegated to the policy, final benchmark task success ranges from 21\% to 87\%. Moreover, six of the eight policies encode the robot's location more strongly than the target object, which suggests that position-dependent shortcuts contribute to poor transfer. Across models, stronger target-directed motion is associated with higher transfer performance in the harness. For \pifive, the transferable grasp is acquired within about two epochs of fine-tuning and can be learned from about five demonstrations per object. A real-robot experiment shows the same pattern, since the policy grasps an object at unseen positions when initialized nearby, even when it fails to reach those positions from the ready pose. Thus, end-to-end failure does not imply failure of the learned grasp skill, and modular evaluation can reveal transferable abilities that conventional benchmarks hide.
\end{abstract}

\section{Introduction}

VLA models are increasingly used as general-purpose robot policies, but their benchmark performance often does not carry over when the task distribution changes. Recent studies show that policies with near-saturated LIBERO performance can collapse under changes to object positions or instructions~\cite{zhou2025liberopro,fei2026liberoplus,jiang2026benchmarking}. On the position swap of LIBERO-PRO, for example, eight policies that achieve 96.8 to 100\% on LIBERO-Object fall to 0 to 18\%. However, this result does not establish that their learned grasp itself fails to generalize. In LIBERO-Object, each target appears in almost the same position across demonstrations, so a policy may learn the grasp while also memorizing how to approach the training position. Once the object moves, the policy can therefore fail before it ever executes the learned grasp. In this paper, we ask which VLAs learn a grasp that transfers to new object positions.

To address this, we introduce \sk, a modular evaluation harness that separates grasping from the other stages of manipulation. \sk grounds a sketched target using perception, moves the gripper next to the object, and then hands control to the evaluated VLA only for the grasp. After the object is lifted, the harness again takes over transport and placement. The same policy can therefore be evaluated both end to end and as an atomic grasp skill, while grounding, reaching, placement, and verification are kept fixed.

This evaluation reveals differences that end-to-end scores hide. Although all eight policies nearly fail the position swap when running alone, their final task success inside the harness ranges from 21\% to 87\%. This score includes the harness-controlled transport and placement after the pick, and we therefore report the policy's lift rate separately as the direct measure of whether it holds and raises the object. Moreover, the strongest policies grasp objects at positions that were not demonstrated for that object, even though they cannot reliably reach those positions from the reset pose. We further examine why some policies transfer better than others and find that several models remain anchored to positions seen during training. In six of the eight policies, the representation used by the action head is more strongly related to the robot's location than to the target object. Across models, stronger target-directed motion is associated with higher transfer performance in the harness.

We also study when this transferable grasp is acquired. For \pifive, it appears within about two epochs and from only a few demonstrations per object, at the same pace as performance on the original task distribution. A small real-robot experiment shows the same qualitative behavior, since a policy trained with the target at one location grasps it at unseen positions when the robot is initialized nearby, while it still fails to reach those positions from the ready pose.

Our contributions are:
\begin{itemize}
  \item A standardized protocol that isolates local pick behavior from approach and transport. \sk evaluates a VLA as an atomic grasp skill while grounding, transport, placement, and verification are kept fixed.
  \item Evidence that models with similar end-to-end collapse differ strongly when the pick phase is isolated. We evaluate eight policies under the same harness and show that end-to-end failure hides differences of up to 65 points in how often they grasp and lift objects at new positions.
  \item Behavioral and input-intervention evidence that links poor transfer to position-dependent action prediction. Several policies remain tied to robot or workspace positions seen during training, which suggests why their grasp behavior does not transfer.
  \item A \pifive case study in which transfer appears within about two epochs and persists with few unique demonstrations. We study when transferable grasping emerges during fine-tuning and validate the same distinction between reaching and grasping on a real robot.
\end{itemize}

\section{Related Work}

\subsection{End-to-End VLAs and Related Benchmarks}

VLAs map instructions and images to actions with a single network built on vision-language pretraining and large robot datasets~\cite{zitkovich2023rt2,kim2024openvla,black2025pi0,black2025pi05}, and fine-tuning recipes such as OpenVLA-OFT~\cite{kim2025oft} have saturated LIBERO~\cite{liu2023libero}. LIBERO-PRO~\cite{zhou2025liberopro} perturbs objects, positions, instructions and environments and finds that policies above 90\% collapse to near zero and continue to grasp after the target has been replaced. Moreover, LIBERO-Plus~\cite{fei2026liberoplus} finds that most policies largely ignore the instruction. Policies that cannot read language already approach the performance ceiling, since a 90M-parameter index-conditioned probe~\cite{jiang2026benchmarking} and a sub-million-parameter visuomotor policy~\cite{sendai2026minerva} achieve near-ceiling performance. This raises the question of whether an LLM is necessary inside a VLA, and end-to-end benchmarks cannot distinguish the generalizability of the models. Similar benchmarking challenges arise in mobile and social robotics, where generative and domain-grounded evaluation suites such as Arena~4.0~\cite{shcherbyna2025arena4}, Arena-Bench~2.0~\cite{shcherbyna2025arenabench2}, D3D-GEN~\cite{shcherbyna2026d3dgen}, and GROVE~\cite{nguyen2026grove} expand scenario diversity, while closed-loop analyses in PEDS~\cite{nguyen2026peds} show that policy rankings shift with simulator and agent-behavior assumptions. Complementary dynamic-scene datasets and video-driven state-space environments likewise target evaluation and transfer under realistic scene variations~\cite{shen2023habitatdyn,wang2026internetvideos}. In manipulation, we keep the LIBERO-PRO benchmark and introduce the \sk harness, which separates the contact-rich grasping action from the other parts of the task.

\subsection{Sketches as Task Specification}

RT-Sketch~\cite{sundaresan2024rtsketch}, RT-Trajectory~\cite{gu2024rttrajectory} and CrayonRobo~\cite{li2025crayonrobo} condition a policy on drawn goal images, paths or marks, which the policy consumes as pixels. Action-Sketcher~\cite{tan2026actionsketcher} has the model emit points, boxes and arrows for each subtask and conditions its \pizero-based action expert on them. RoVI/VIEW~\cite{li2025rovi} is closest in input but resolves keypoints on the drawing to pixels, whereas our grounding segments the circled object and measures its center and extent. In contrast, the sketch in \sk specifies the task to the planning layer and is not an input to the policy at any stage, so any policy can be evaluated under it.

\subsection{Modular Execution and Grasp Generation}

Free-space motion is solved without learning by motion planners, and many rigid-object grasps are produced by grasp generators trained on large grasp datasets rather than on task demonstrations~\cite{fang2023anygrasp,murali2026graspgen}. SkipVLA~\cite{agrawal2026skipvla} and Local Policies~\cite{dalal2025local} assign free space to a planner and contact to a learned policy, and work on skill chaining~\cite{rui2026handoff,yang2025boss} shows that one skill's terminal state can be out of distribution for the next. A parallel line of work in mobile navigation combines conventional global planners with learned local obstacle-avoidance policies through modular frameworks, waypoint generators, and hierarchical time-space optimization~\cite{kastner2021arenarosnav,kastner2021connecting,kastner2021waypoint,kastner2023hybrid}, while memory-aided and semantic reinforcement learning policies improve local decision-making in partially observable and crowded scenes~\cite{kastner2021memory,kastner2022humanfollowing,kastner2022safety}. More broadly, recent work in agentic robotics formalizes task orchestration, action generation, and verification as distinct architectural layers~\cite{wang2026agentic}. These modular systems adopt the planner-policy split to improve execution and report the success of the combined system. Unlike them, we use the same split as a benchmark and as a method for generalization.

\begin{figure*}[t]
\centering
\includegraphics[width=\textwidth]{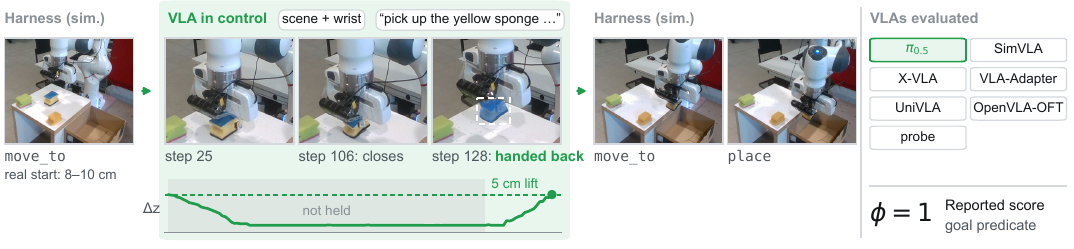}
\caption{\textbf{Only the pick is handed to the VLA; the rest is identical for every policy.} The harness brings the hand close to the circled object, the policy acts until the object is held and has risen 5~cm, and the harness then carries and places it the same way for every policy. The score is the goal predicate $\phi$. Frames and the gripper-height trace $\Delta z$ illustrate the stages with a real-robot episode of \pifive (Sec.~\ref{sec:real}), which ran without the harness: the policy started 8 to 10~cm from the sponge and also carried and placed it. The blue mask indicates the held sponge.}
\label{fig:harness}
\end{figure*}

\section{System Design}

A sketch names an object and a target, but the robot needs metric positions, a grasp and a stopping criterion. The \sk framework bridges this gap with four layers (Fig.~\ref{fig:teaser}, bottom left). Each layer is defined by an interface, which makes it swappable, and by a prohibition, which keeps it from contaminating what another layer measures. As a result, an experiment can hold three layers fixed while varying one. The following subsections introduce the four layers.

\subsection{Planner}

The planner is rule-based and decomposes the task into subtasks, for which it emits skill calls whose arguments are symbols, namely the circled object and the goal indicated by the arrow. Metric positions come only from grounding. When verification reports a failed step, the planner retries it up to a fixed number of attempts.

\subsection{Grounding}

Grounding converts the object and goal symbols into metric positions from SAM~2~\cite{ravi2025sam2} masks, which are prompted by the circle, and from a depth scan that moves the wrist camera along an arc, which a physical robot can perform as well. Errors in this layer are silent, because a wrong position is still a valid number and the arm will move to it. A hand-drawn circle is rarely centered and its center pixel often falls on the table behind the object, so a circle is resolved by a majority vote over the segmentation labels inside it. Decoupling semantic segmentation and geometric localization from downstream control follows a broader robotics design principle seen in semantic neural mapping, odometry-less dynamic localization, and spatial anticipation or imagination modules that infer metric scene structure from partial sensor views~\cite{shen2021spatial,shen2022imagination,shen2023neuralslam,shen2024odometryless}.

\subsection{Skills}

The harness provides four skills: \code{pick}, \code{vla\_pick}, \code{move\_to} and \code{place}. The learned policy enters only through \code{vla\_pick}, where it acts until the object is held and has risen 5~cm, or until its step budget runs out. GraspGen~\cite{murali2026graspgen} runs as the \code{pick} skill, which provides a reference grasp without any VLA.

\subsection{Verification}

A structured predicate over sensed state (\code{holding}, \code{object\_in}, \code{object\_near}, or \code{object\_lifted}) decides whether each subtask has finished. A VLM judges the frames only when no predicate applies, and in the experiments of this paper it is not called. The verdict steers the loop, while the reported score is the benchmark's own goal predicate, read once after the rollout. For six of the eight policies, the harness's checks report lower success than the benchmark predicate (e.g., 67\% versus 87\% for the LoRA), which shows that the harness does not grade itself generously.

\section{Evaluation}

This section evaluates VLA grasp transfer from several complementary perspectives. We first introduce the experimental setup and compare the policies both end to end and inside the \sk harness. We then analyze why some policies transfer better than others. In a hover test, we place the gripper above the moved target and compare whether the policy representation follows the object or the robot's training-time position. We also perturb the reported robot state and camera inputs to identify which observations anchor the predicted motion to a location. Subsequently, we study how training duration and the number of demonstrations affect grasp transfer. Finally, we validate the main findings on a real robot.

\subsection{Experimental Setup}

\subsubsection{Suites}
We use LIBERO-Object~\cite{liu2023libero} and the position swap of LIBERO-PRO~\cite{zhou2025liberopro}, which moves the objects to each other's positions by 16 to 26~cm and leaves the instruction, task index, object set and goal predicate unchanged. LIBERO-PRO generates these scenes without a fixed seed, and we therefore release the generated scene files used in our experiments. We also use the task cell of LIBERO-PRO, which keeps each scene and makes a different object in it the goal. Episode $e$ of task $t$ starts from initial state $e$ of that task, so that 100-episode runs use initial states 0 to 9 of every task and 500-episode runs use states 0 to 49. Perception is sensor-only in every condition: the simulator's state is not read, and the goal predicate from the simulator is withheld from the planner.

\subsubsection{Policies}
Eight policies go into the pick slot: the released \pifive LIBERO checkpoint~\cite{black2025pi05,openpi2025}; our LoRA~\cite{hu2022lora} fine-tune of the \pifive base on the 500 LIBERO-Object demonstrations (learning rate $5\times10^{-5}$, batch 24, 12k steps or 3.9 epochs); the public LIBERO-Object checkpoints of SimVLA~\cite{luo2026simvla}, OpenVLA-OFT~\cite{kim2025oft}, UniVLA~\cite{bu2025univla}, VLA-Adapter~\cite{wang2026vlaadapter} and X-VLA~\cite{zheng2026xvla}; and the task-index probe of Jiang et al.~\cite{jiang2026benchmarking}, which we call the probe. The probe consists of a DINOv2~\cite{oquab2024dinov2} ViT-B/14 encoder and an MLP (about 90M parameters) that receives a task index instead of language. Table~\ref{tab:main} lists the cameras and state each policy receives. Each policy gets the image preprocessing, prompt format, state and action cadence of its own LIBERO evaluation code, except that the probe executes 5 of its 15 predicted actions per query. On the original suite, every released checkpoint run through our adapters reproduces its published success within 2 points (UniVLA with a 300-step budget). The step budget per attempt is 200 steps, 350 for VLA-Adapter and 600 for X-VLA, which commands absolute end-effector poses and executes its full 30-waypoint chunk before querying again.

\subsubsection{Conditions}
We evaluate the policies under two conditions. Without the harness, the policy runs alone from the reset pose with its own LIBERO evaluation loop (280 steps). We ran \pifive, the LoRA, OpenVLA-OFT, VLA-Adapter and the probe ourselves with 100 episodes each (for \pifive, LIBERO-PRO reports 17.0\% against our 18.0\%), and for SimVLA, X-VLA and UniVLA we use the published LIBERO-PRO results~\cite{zhou2025liberopro,luo2026simvla}. With the harness, every episode runs \code{move\_to}, \code{vla\_pick}, \code{move\_to} and \code{place} (Fig.~\ref{fig:harness}). The hand-off pose is 6~cm from the circled object's surface (the hand ends 6 to 9~cm away in 94\% of episodes, median 7~cm), and the policy is prompted with ``pick up the X'' (or the training sentence that begins with it), where X is the circled object. One synthetic sketch is generated per episode, consisting of a circle on the goal object and an arrow to the basket. The policy gets three pick attempts and no fallback takes over, so every successful grasp comes from the policy. We run 500 episodes for the two \pifive checkpoints and 100 for the other policies and for GraspGen on the swap (500 on the original suite).

\begin{figure}[t]
\centering
\includegraphics[width=0.9\columnwidth]{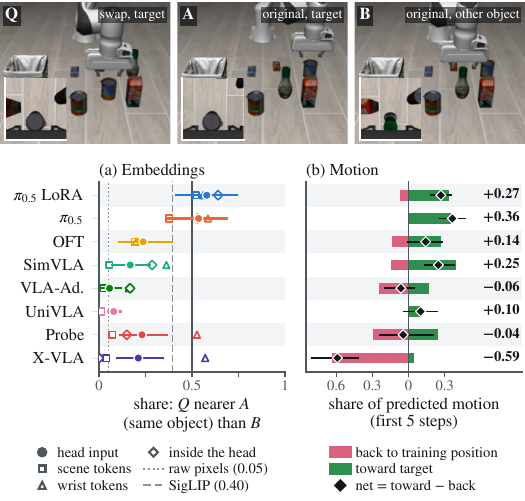}
\caption{\textbf{Hover test above the moved target.} \textit{Top:} one example (scene camera; wrist camera inset). $Q$: swap layout, gripper above the alphabet soup, which has moved onto the original position of the salad dressing. $A$: original layout, gripper above the soup at its training position. $B$: original layout, gripper at the place of $Q$, above the salad dressing. (a) Share of comparisons in which $Q$ is closer to $A$ (same object) than to $B$ (same place). (b) Predicted sideways motion back toward the training position (left) and toward the target (right); diamonds and numbers: net motion. 420 query frames at the hand-off clearance (6 to 9~cm), of which (b) uses the 371 whose target lies more than 2~cm to the side; intervals are 90\%, bootstrapped over the ten tasks. Rows are ordered by harness success on the swap (Table~\ref{tab:main}).}
\label{fig:hover}
\end{figure}

\subsection{Transferable Pick Behavior Hidden by End-to-End Failure}

Table~\ref{tab:main} gives each policy's success without and with the harness. The harness score is the benchmark's final task-success predicate after the VLA-controlled pick and the harness-controlled transport and placement, and it is therefore not a direct grasp-success metric. We report Lifted separately as the fraction of episodes in which the policy holds and raises the object, and S$|$L as final task success conditioned on a successful lift.

\subsubsection{End-to-End Performance Under the Position Swap}
All eight policies score 96.8 to 100\% on the original suite, and under the position swap without the harness they fall to 0 to 18\%. OpenVLA-OFT and our \pifive LoRA read the instruction, yet they fail almost as completely as the probe, which cannot read it.

\subsubsection{Isolating the Pick Reveals Large Differences}
Inside the harness, the released \pifive reaches 82.0\% final task success over 500 swap episodes, up from 18\% end to end, and our LoRA reaches 86.8\%, up from 5\%. Their corresponding lift rates are 92.4\% and 93.8\%. Besides grounding the target and bringing the hand close, the harness carries and places the object and allows three attempts, but the second and third attempts add at most 11 points to any policy. For the four strongest policies, most of the end-to-end collapse therefore lies outside the grasp, where an end-to-end score cannot tell it apart from a failed grasp. Moreover, every policy gains, including the probe, which cannot read the instruction (0 to 39\%). On the original suite, the harness costs at most 10 points (87 to 100\%), so it handicaps the policies it hosts only slightly.

\subsubsection{Comparison with a Grasp Generator}
GraspGen reaches 60\% final task success on the swap without any VLA. Only the two \pifive checkpoints exceed it, by 22 and 27 points, whereas OpenVLA-OFT, SimVLA and VLA-Adapter cannot be separated from it at 100 episodes and UniVLA, the probe and X-VLA fall below it. On the off-spot targets, GraspGen succeeds in only 44\% of the episodes (Table~\ref{tab:main}). There, OpenVLA-OFT and SimVLA also exceed it, with 70\% and 64\%. Both differences are significant ($p = 0.004$ and $0.027$). With grounding, transport and stopping held fixed, the pick is the only component that changes between policies.

\subsubsection{Transfer Under a Task-Target Perturbation}
The task cell leaves every object where training put it and makes a different object the goal, and in the harness, the sketch names this object. When the policy runs end to end, it is told to pick the scene's original object while the predicate scores another, so results without the harness are low (0 to 8\%). In the harness, the released \pifive solves 94\%, the LoRA 79\% and SimVLA 66\%, while OpenVLA-OFT, UniVLA, VLA-Adapter and the probe reach 21 to 30\% and X-VLA 8\%, even though they are prompted with the correct object (the probe, which reads no language, is aimed by the task index) and the hand is placed beside it. The LoRA, which leads on the swap, trails the released checkpoint here by 15 points, since it lifts the object in 91 episodes against 100 ($p = 0.003$) and 87\% of its lifts succeed against 94\% ($p = 0.14$). As on the swap, every policy gets three pick attempts.

\subsubsection{Replication on a Second Swap Cell}
Because the swap cell is generated without a fixed seed, we repeat the harness evaluation on a second, independently generated cell that puts the target in a different region in nine of the ten tasks (100 episodes per policy). The ranking of the eight policies is largely preserved ($\rho = 0.95$, $p = 0.001$), and the same four policies, both \pifive checkpoints, SimVLA and OpenVLA-OFT, score above GraspGen on both cells, although three policies improve by 15 to 22 points. Small differences between strong policies, such as the order of the two \pifive checkpoints, should therefore not be read from a single cell.

\begin{table*}[t]
\caption{Success (\%) on the original LIBERO-Object, LIBERO-PRO's position swap and its task cell. $^\dagger$: our run; other values without the harness are published~\cite{zhou2025liberopro,kim2025oft,openpi2025,luo2026simvla,bu2025univla,wang2026vlaadapter,zheng2026xvla}. With the harness, $n$=100, except 500 for the two \pifive checkpoints on the swap and for GraspGen on the original; brackets: 95\% interval. On/off spot: on/off positions where another task's target stood in training (Sec.~\ref{sec:factors}). Harness: final benchmark task success after the VLA-controlled pick and harness-controlled transport and placement. Lifted: fraction of episodes in which the VLA holds and raises the object during a pick; S$|$L: final task success conditioned on a lift; six LoRA and two X-VLA episodes succeed without a recorded lift, the object reaching the basket during the policy's own attempts. Cams: scene (S), wrist (W). --: not run or not published.}
\label{tab:main}
\centering
\scriptsize
\setlength{\tabcolsep}{3.2pt}
\begin{tabular}{@{}lll cc cccccc cc@{}}
\toprule
 & & & \multicolumn{2}{c}{Original} & \multicolumn{6}{c}{LIBERO-PRO position swap} & \multicolumn{2}{c}{LIBERO-PRO task cell} \\
\cmidrule(lr){4-5}\cmidrule(lr){6-11}\cmidrule(lr){12-13}
Policy & Cams & State & no harness & harness & no harness & harness & on spot & off spot & Lifted & S$|$L & no harness & harness \\
\midrule
\pifive LoRA (ours) & S+W & none & 97.6$^\dagger$ & 93.0 & 5.0$^\dagger$ & 86.8 [83.6, 89.5] & 82.0 & 88.9 & 93.8 & 91.3 & 0.0$^\dagger$ & 79.0 \\
\pifive & S+W & none & 98.2 & 94.0 & 18.0$^\dagger$ & 82.0 [78.4, 85.1] & 81.3 & 82.3 & 92.4 & 88.7 & 1.0 & 94.0 \\
OpenVLA-OFT & S+W & 8-D & 98.4 & 97.0 & 4.0$^\dagger$ & 71.0 [61.5, 79.0] & 73.3 & 70.0 & 89.0 & 79.8 & 0.0$^\dagger$ & 24.0 \\
SimVLA & S+W & 8-D & 99.8 & 97.0 & 1.0 & 68.0 [58.3, 76.3] & 76.7 & 64.3 & 85.0 & 80.0 & 4.0 & 66.0 \\
VLA-Adapter & S+W & 8-D (ignored) & 99.6 & 97.0 & 0.0$^\dagger$ & 50.0 [40.4, 59.6] & 80.0 & 37.1 & 58.0 & 86.2 & 0.0$^\dagger$ & 26.0 \\
UniVLA & S & none & 96.8 & 87.0 & 0.0 & 45.0 [35.6, 54.8] & 63.3 & 37.1 & 53.0 & 84.9 & 0.0 & 21.0 \\
Probe (no language) & S+W & 8-D, task index & 100.0$^\dagger$ & 100.0 & 0.0$^\dagger$ & 39.0 [30.0, 48.8] & 26.7 & 44.3 & 55.0 & 70.9 & 0.0$^\dagger$ & 30.0 \\
X-VLA & S+W & 20-D absolute & 98.6 & 94.0 & 2.0 & 21.0 [14.2, 30.0] & 70.0 & 0.0 & 29.0 & 65.5 & 8.0 & 8.0 \\
\midrule
GraspGen (no VLA) & -- & -- & -- & 58.0 & -- & 60.0 [50.2, 69.1] & 96.7 & 44.3 & 68.0 & 88.2 & -- & -- \\
\bottomrule
\end{tabular}
\end{table*}

\subsection{Factors Associated with Transfer}
\label{sec:factors}

Inside the harness, every policy starts from the same situation, with the gripper placed beside a target located differently from the demonstrations. In every LIBERO-Object task, the target starts within about 2~cm (rms) of one position in all 50 demonstrations, and the approach procedure is therefore the most consistent part of the recorded data. We replay 50 demonstrations from one task (7,808 frames) and, for each frame, retrieve the five most similar frames from other demonstrations by SigLIP~\cite{zhai2023siglip} features. Their actions disagree least during the approach from the reset pose (0.06 of the action variance) and most in the fifteen steps after the gripper closes (0.39). During the grasp-and-lift procedure, a frame showing the gripper lifting and another showing it still descending can look similar, even though they correspond to different actions. Moreover, the learned feature representations explain only in part why some policies perform better than others. How much the features change from the base model, measured by linear CKA~\cite{kornblith2019cka}, does not order the policies by harness success ($\rho = -0.67$, $p = 0.08$), and of the measures of how well they separate look-alike frames that require different actions, only that at the input of the action head does ($\rho = 0.74$, $p = 0.046$). We therefore evaluate each policy directly in the situations created by the harness.

\subsubsection{Hover Test: Object Identity and Position}
The swap of LIBERO-PRO moves each target by 16 to 26~cm onto the original position of another object $Y$. With inverse kinematics, we place the gripper above the moved target, vertically or tilted by 15 or 30$^\circ$ at eight azimuths, with the grip site aimed at 6, 7, 8 or 9~cm from the target's collision box, the clearance at which the harness hands over, and render the frame $Q$ without stepping the simulator. Of the 680 poses (ten tasks), 543 were rendered and 420 lie in the hand-off range. Two reference frames, $A$ and $B$, share the relative pose of $Q$ (Fig.~\ref{fig:hover}, top). If a policy encodes which object is below the gripper, $Q$ lies closer to $A$, and if it encodes where the arm is, $Q$ lies closer to $B$. We also perform the comparison in the reverse direction, where $A$ is compared with $Q$ (same object) and with a frame $C$ in which, in the swap layout, the gripper is above the object that now stands at $A$'s place (same place). Together, this gives 809 comparisons (404 against $B$ and 405 against $C$). By appearance, $Q$ resembles $B$, since raw pixels pick $A$ in 5\% of them and SigLIP features in 40\%. We also read the motion that each policy predicts at $Q$ and split the direction of the first five predicted actions into a downward part, a sideways part toward the target below, and a sideways part back toward the target's training position. Net motion is the part toward the target minus the part back, measured on the 371 query frames whose target lies more than 2~cm to the side.

\subsubsection{Target-Directed Motion Is Associated with Transfer}
Fig.~\ref{fig:hover}b splits the sideways part of each policy's predicted motion above the moved target into motion toward the target (green) and back toward its training position (red), and the diamond marks the net motion, their difference. Net motion is largest for both \pifive models and SimVLA ($+0.25$ to $+0.36$), smaller for OpenVLA-OFT and UniVLA ($+0.14$ and $+0.10$), around zero for VLA-Adapter and the probe ($-0.06$ and $-0.04$), and strongly negative for X-VLA ($-0.59$), which also pulls back the most (0.64). Net motion follows harness success over the eight policies. However, it does not order neighboring policies, since the two \pifive models, OpenVLA-OFT and SimVLA, and VLA-Adapter and UniVLA (and the probe) appear in reverse order of success, so the correlation is driven by the separation between the strongest policies and the rest. In the embeddings, the action-head input of six policies picks the object in only 6 to 24\% of the comparisons, and that of the two \pifive models in 54\% and 58\%.

\begin{figure}[t]
\centering
\includegraphics[width=0.9\columnwidth]{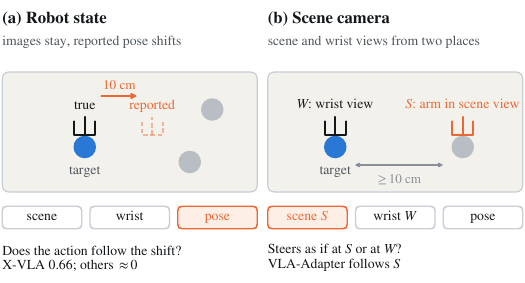}
\caption{\textbf{Tests of what anchors a policy on location} (Sec.~\ref{sec:anchor}). Each test changes one input of the policy (orange) and measures how its predicted motion responds. Top-down sketches of the table; blue: target object, dashed circle: its training position, grey: other objects. Results are in Fig.~\ref{fig:anchor}.}
\label{fig:anchortests}
\end{figure}

\subsubsection{Transfer Beyond Remembered Positions}
These positions are shared, since the targets of the ten tasks stand at only two positions, five tasks each. In three tasks of our swap cell, the relocated target therefore ends up within 3~cm of a position used by another target during training. We call these episodes on-spot, and all remaining episodes are off-spot (Table~\ref{tab:main}). A policy that returns to a remembered training position may still succeed on an on-spot episode, so off-spot success provides a cleaner measure of transfer to a new position. The four strongest policies do not perform significantly better on-spot than off-spot, and our LoRA even performs slightly worse there, with 82\% success on-spot versus 89\% off-spot ($p = 0.044$). In contrast, UniVLA, VLA-Adapter, and X-VLA achieve 63 to 80\% success on-spot but only 0 to 37\% off-spot, and X-VLA lifts an off-spot target in only 1 of 70 episodes and solves none. These differences are significant at the episode level. Across the eight policies, those with larger net motion toward the relocated object also achieve higher off-spot success ($\rho = 0.91$, $p = 0.003$).

\subsection{Inputs That Anchor Policies to Position}
\label{sec:anchor}

A policy that steers back toward the training position must take its own location from some input. We find that X-VLA relies on its 20-D proprioceptive state, which can provide a shortcut for predicting actions. In contrast, VLA-Adapter mostly infers the end-effector location from the scene image. SimVLA and the \pifive LoRA do so in part, whereas OpenVLA-OFT and the probe combine both cameras. These tests use hover frames from an earlier rendering.

\subsubsection{Sensitivity to Proprioceptive State}
We keep both camera images of a frame above the moved target and shift only the end-effector position in the reported state by 10~cm along $\pm x$ or $\pm y$, leaving orientation and gripper unchanged. We evaluate each model on 616 different inputs. The waypoints of X-VLA follow 66\% of the shift, whereas OpenVLA-OFT, SimVLA and the probe change by at most 6\%, slightly against the shift, and the output of VLA-Adapter changes only at bfloat16 rounding. Both \pifive models receive no robot state, so their input does not change at all. We also test how sensitive the prediction of X-VLA is to its images by replacing them with those of the matching frame above the training position, and find its first five waypoints much less sensitive to them than to its reported pose.

\begin{figure}[t]
\centering
\includegraphics[width=0.9\columnwidth]{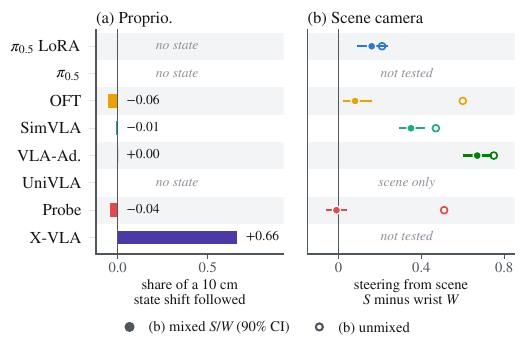}
\caption{\textbf{What anchors a policy on location.} Two tests that each change one input. (a) Robot state: we shift the reported end-effector position by 10~cm and keep the images. The bar shows how much the action follows the shift (for X-VLA, the share of the shift its absolute targets move; 0: the state is ignored). (b) Scene camera: we pair the scene view with the arm at one place ($S$) with the wrist view from another place ($W$), at least 10~cm away. Positive: the policy steers as if it were where the scene camera shows the arm. Released \pifive and X-VLA: not tested.}
\label{fig:anchor}
\end{figure}

\subsubsection{Sensitivity to Scene-Camera Position Cues}
VLA-Adapter ignores its proprioceptive state, so it must read its location from the images. We combine the scene view of one frame, with the arm above an object at $S$, with the wrist view of a frame with the arm above a different object at $W$, at least 10~cm away. The directions from $S$ and from $W$ to the target's training position differ by more than 45$^\circ$. We test whether the action head determines its motion primarily from the scene camera or the wrist camera, and the difference is positive if the policy locates itself where the scene camera shows the arm. VLA-Adapter scores $+0.67$ [0.60, 0.74] (90\% interval over tasks), close to its $+0.75$ on unmixed frames, which indicates that it locates itself primarily from the scene camera. SimVLA ($+0.35$) and the \pifive LoRA ($+0.16$) rely less on the scene camera, and OpenVLA-OFT ($+0.08$) and the probe ($-0.01$) combine both cameras. UniVLA sees only the scene camera, so it can locate itself only from the arm in that view.

\subsection{Emergence of Transfer During \pifive Fine-Tuning}

We next study when the transferable grasp emerges during training and how much demonstration data it requires, and we vary both the number of training steps and the number of demonstrations per object. The results show that the transferable skill is learned within about two epochs and from relatively little data, at the same pace as performance on the original benchmark.

\begin{table}[t]
\caption{Real robot: successes out of 20 episodes per condition, with 95\% intervals. The four-demonstration policy is not tested in its demonstrated cell. Epochs: passes over the demonstration frames at a batch of 24.}
\label{tab:real}
\centering
\footnotesize
\begin{tabular}{@{}llcc@{}}
\toprule
Demonstrations & Steps (epochs) & Near start & Ready pose \\
\midrule
Full set (20), all cells & 3k (20) & 15/20 [53, 89] & 8/20 [22, 61] \\
Four, upper-left cell & 1k (30.7) & 10/20 [30, 70] & 0/20 [0, 16] \\
Four, upper-left cell & 3k (92) & 0/20 [0, 16] & 0/20 [0, 16] \\
\bottomrule
\end{tabular}
\end{table}

\subsubsection{Transfer Develops Within Two Epochs}
\pifive learns the grasp that survives the swap within about two epochs. Since the runs below allow two or three pick attempts, we report first-attempt success (solved after a single pick by the policy). The LoRA trained on all 500 demonstrations reaches 43\% after 1k steps (0.32 epochs) and 58\% after 2k (0.65 epochs), below the 12k checkpoint re-run at $n=500$ (82\%, $p < 10^{-4}$; Fig.~\ref{fig:training}a), and 83\% at 6k (1.9 epochs), which cannot be separated from it ($p = 1.0$). On the original suite without the harness, it improves from 71\% at 1k steps and 84\% at 2k to 97 to 98\% at 6 to 7k. Thus, the transferable part of the skill is learned at the same pace as success on the original suite, and both level off after about two epochs.

\subsubsection{Transfer with Limited Demonstration Data}
\begin{figure}[t]
\centering
\includegraphics[width=0.4\textwidth]{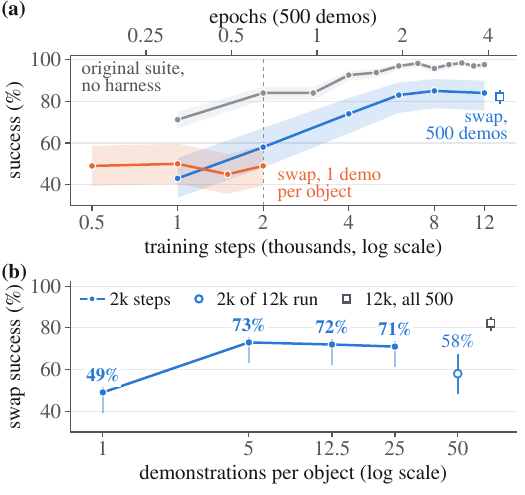}
\caption{\textbf{When the grasp is learned, and from how much data.} First-attempt success on the position swap in the harness (an episode solved after a single pick by the policy). (a) Across training steps for the \pifive LoRA trained on all 500 demonstrations (blue; square: the 12k checkpoint rerun with $n$=500) and on one demonstration per object (orange). Grey: the 500-demonstration policy on its own on the original LIBERO-Object ($n$=500). Dashed: 2k steps (0.65 epochs). (b) At 2k steps for 1 to 25 demonstrations per object, with a schedule that ends at 2k (blue line); open circle: 50 per object, the 2k checkpoint of the 12k-step run; square: all 500 at 12k steps ($n$=500). 95\% intervals; $n$=100 per point unless noted.}
\label{fig:training}
\end{figure}

We train the same recipe on 250, 125, 50 and 10 demonstrations (25, 12.5, 5 and 1 per object), with the learning-rate schedule compressed to 2k steps (Fig.~\ref{fig:training}b). Five demonstrations per object already reach 73\%, and 12.5 and 25 per object 72\% and 71\% ($p \geq 0.88$ against five). One per object reaches 49\% ($p = 0.001$), close to the first attempt of GraspGen (55\%, $p = 0.48$), and more training, up to 2k steps (31 epochs), does not lower it (45 to 50\%). The 2k checkpoint of the 12k-step run (50 per object, 58\%) is left out of this comparison, since its learning rate has not yet decayed. Thus, \pifive learns a transferable grasp from about five demonstrations per object, but with a single demonstration per object, the grasp is less reliable.

\subsection{Real-Robot Case Study}
\label{sec:real}

We also conduct a real-robot experiment to examine whether the grasping behavior of the fine-tuned \pifive models transfers to moved objects.

\subsubsection{Real-Robot Setup}
The real-robot task requires a Franka arm to pick up a target sponge from among three sponges. We fine-tune \pifive from its base checkpoint with LoRA at a batch of 24 and action chunks of ten, on a front camera and a wrist camera at 224~px and with the same instruction in every demonstration. The robot executes the first action of each chunk, and each action specifies an end-effector pose that is executed through MoveIt~\cite{coleman2014moveit} inverse kinematics to a joint trajectory controller. An episode succeeds if the robot holds the goal sponge stably more than 10~cm above the table within 350 steps, in a single attempt, and picking another sponge is a failure. Every demonstration starts from the ready pose, and in the full set the three sponges are repositioned for each of 20 demonstrations, so that the goal sponge appears in all nine cells. In the four-demonstration set, the goal sponge is in the upper-left cell in all four demonstrations, which mirrors LIBERO-Object, and this policy is tested only in the eight other cells. The policy starts either 8 to 10~cm from the goal sponge (near), slightly farther than the hand-off in our harness, or from the ready pose.

\begin{figure}[t]
\centering
\includegraphics[width=\columnwidth]{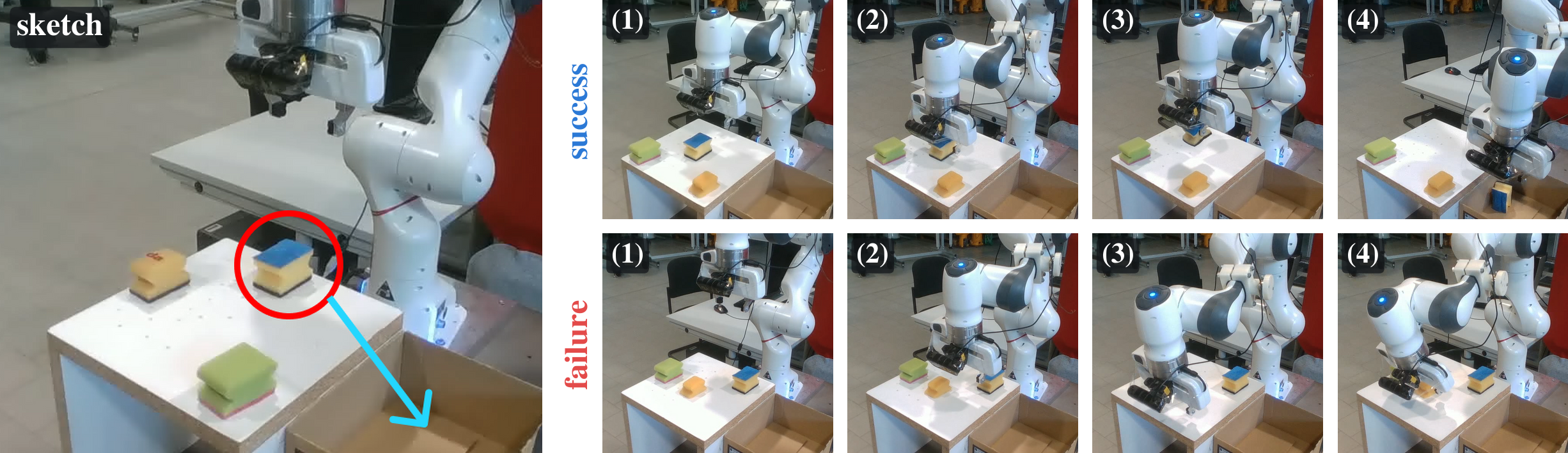}
\caption{\textbf{Real robot.} \textit{Left:} the sketch, circling the goal sponge (yellow, blue top). \textit{Top:} starting near it, the robot grasps (1 to 2), lifts (3) and places it (4). \textit{Bottom:} from the ready pose, it approaches it (1 to 2), then grasps another sponge (3 to 4).}
\label{fig:real}
\end{figure}

\subsubsection{Real-Robot Results}
The policy trained on the full set for 3k steps picks up the goal sponge in 15 of 20 episodes from the near start and in 8 of 20 from the ready pose ($p = 0.054$; Table~\ref{tab:real}). Its demonstrations already cover every cell, so this comparison does not test transfer to new positions, whereas the four-demonstration policy does. After 1k steps, it succeeds in 10 of 20 episodes from the near start and in none from the ready pose. From the ready pose, the arm moves in every episode to the upper-left cell, where the goal sponge stood in every demonstration. Four demonstrations at one position therefore teach a grasp that works at positions the policy did not see, once the arm is placed next to the sponge, which matches the pattern observed in the simulated position-swap evaluation. Training on the same four demonstrations for 3k steps fails on every grasp in both conditions, which indicates that earlier stopping can be beneficial when fine-tuning with few demonstrations.

\section{Discussion}

\subsection{What Makes a VLA a Transferable Grasp Skill}

Three properties are associated with transfer in our comparison. With eight policies that differ in many ways, they are hypotheses for future ablations and not established causes. First, the policies that transfer tie their actions less to absolute position, since both \pifive models receive no robot state and the LoRA takes little of its location from the scene camera ($+0.16$), while the absolute proprioception of X-VLA and the reading of the arm from the scene camera by VLA-Adapter ($+0.67$) pull them back to where the target stood in training (Fig.~\ref{fig:anchor}). Second, their image features can depend on the instruction, because in the prefix of \pifive the image tokens attend to it, whereas in the causal Prismatic~\cite{karamcheti2024prismatic} backbones of OpenVLA-OFT, VLA-Adapter and UniVLA and the SmolVLM~\cite{marafioti2025smolvlm} backbone of SimVLA they precede the text and cannot read it. The action transformer of SimVLA, which reads both, partly recovers the object (embedding score 0.29 inside the head against 0.17 at its input; Fig.~\ref{fig:hover}a). Third, they see the object up close, and UniVLA, which has no wrist camera, barely moves sideways above the moved target (0.10 toward, 0.00 back).

\subsection{Why End to End Fails, and What to Use Instead}

The approach from the reset pose is the most consistent part of the demonstrations and ends at nearly the same spot in every demonstration, so a policy can fit it as a memorized trajectory. The grasp, where look-alike frames carry opposite actions, is the part it must learn from the image. Therefore, we recommend using a VLA where its demonstrations are informative. A \pifive fine-tuned on about five demonstrations per object for 2k steps is a grasp skill that beats a grasp generator inside a modular system, while sensing and planning supply the approach to new positions. Fewer demonstrations make this skill less reliable. On the real robot, longer training on four demonstrations will downgrade the learned skill.

\subsection{Limitations}

We evaluate one suite in one simulator, plus a small real-robot test, and SAM~2 mislocalizes some objects (the ketchup in 26 of 50 swap episodes). The analysis of Sec.~\ref{sec:factors} is correlational over eight policies that differ in more than architecture, and net motion is measured on the first chunk and not in closed loop.

\section{Conclusion}

End-to-end benchmarks measure complete task success, but they do not reveal which learned abilities fail under distribution shift. With \sk, we separate grasping from grounding, reaching, placement, and verification, and evaluate VLAs under a controlled local-pick condition. On the position swap of LIBERO-PRO, policies that achieve only 0 to 18\% success end to end reach 21 to 87\% final task success when only the pick is delegated to the policy, while their lift rates range from 29\% to 94\%. The distinction shows why final harness success and grasp success should not be conflated, and why end-to-end failure does not imply that the learned grasp fails to transfer. Across models, stronger target-directed motion is associated with higher transfer performance, while several lower-performing policies remain more strongly tied to positions seen during training. For our \pifive LoRA, the transferable grasp emerges within about two epochs and from about five demonstrations per object. Our real-robot experiment shows the same pattern, since the grasp transfers to unseen positions even when reaching from the ready pose fails. These results motivate evaluating VLAs both as complete systems and as individual skills. The harness, evaluation scripts, and swap- and task-cell files will be released.

\bibliographystyle{IEEEtran}
\bibliography{refs_ral}

\end{document}